\documentclass[final,5p,twocolumn,nopreprintline]{elsarticle}
\usepackage{fontspec}
\defaultfontfeatures[texgyretermes-regular.otf]{
  BoldFont=texgyretermes-bold.otf,
  ItalicFont=texgyretermes-italic.otf,
  BoldItalicFont=texgyretermes-bolditalic.otf
}
\usepackage{graphicx}
\usepackage{placeins}
\usepackage{balance}
\usepackage{amsmath}
\usepackage{unicode-math}
\usepackage{booktabs,tabularx,array}
\usepackage{xcolor}
\usepackage[colorlinks=true,linkcolor=blue,citecolor=blue,urlcolor=blue]{hyperref}
\biboptions{sort&compress}
\hypersetup{pdftitle={BioCL-MP: Biological Correspondence Learning for Missing-Modality Prediction in Wild Ginseng Assessment},pdfauthor={Taolue Liu, Yulu Wang, Tingting Yao, Xuesong Liu}}
\newcommand{\doi}[1]{\href{https://doi.org/#1}{\nolinkurl{doi:#1}}}

\begin{document}
\begin{frontmatter}
\title{BioCL-MP: Biological Correspondence Learning for Missing-Modality Prediction in Wild Ginseng Assessment}
\nonumnote{Preprint.}
\author[zju]{Taolue Liu\corref{firstcor}}
\ead{liutaolue@zuaa.zju.edu.cn}
\author[zju]{Yulu Wang}
\ead{yulu.wang@zju.edu.cn}
\author[zju]{Tingting Yao}
\ead{yaotingting94@zju.edu.cn}
\author[zju]{Xuesong Liu\corref{cor}}
\ead{liuxuesong@zju.edu.cn}
\cortext[firstcor]{First corresponding author.}
\cortext[cor]{Corresponding author.}
\affiliation[zju]{op={},organization={Zhejiang University}}
\begin{abstract}
Appraisers assess wild ginseng by examining the shape and surface of the root. From a current observation, we aim to estimate the morphology score recorded for the initial acquisition and identify the recorded water-treatment stage. Can cross-modal prediction guide fusion for both tasks and help a model trained with point clouds assess roots from images and specimen records alone? We introduce BioCL-MP, which predicts each visual modality's global representation from the other. To learn separate weights for the two tasks, it combines feature content with prediction cues computed as cosine distances between local visual features and the predictions for their modality. Without point clouds at inference, the trained model sets the cues to zero and reweights images and structured data. We evaluate 421 wild ginseng roots across 20 random seeds, keeping each root's acquisitions in one fold. Under the root-based split with complete inputs, prediction cues increase expected balanced accuracy (the class-balanced mean true-class probability) by 19.39 and 0.98 percentage points with separate and shared weights, respectively. Separate weights also yield a larger reduction in scoring error. With matched complete inputs, BioCL-MP improves both metrics on average over four published baselines. Under the same split, when inference uses images and structured data alone, BioCL-MP trained with point clouds achieves 3.27\% lower scoring mean absolute error and 10.00 percentage points higher expected balanced accuracy than the model trained on those inputs alone. This could support morphology scoring and treatment checks during procurement and warehouse intake without on-site 3D scanning.
\end{abstract}
\begin{keyword}
Multimodal fusion \sep Missing modalities
\sep Point clouds \sep Plant specimen assessment
\end{keyword}
\end{frontmatter}

\section{Introduction}
\label{sec:introduction}
Appraisers assess wild ginseng by examining the main root, surface markings, and fine roots \cite{jilin2024ginseng,chp2025ginseng}. For a given root, the reference morphology score stays fixed across acquisitions, while the recorded water-treatment stage can change. We use the same observations to predict both targets. Color (RGB) images show surface appearance, and three-dimensional point clouds capture root geometry. We also use current weight, age group, and origin as structured inputs.

Provincial authorities in Jilin, China, reported an output value of RMB 105.29 billion across the ginseng value chain in 2025 \cite{jilin2026ginsengindustry}. At procurement and warehouse intake, a reference morphology score would give appraisers a common basis for comparing roots observed under different treatment conditions. A separate treatment estimate would show how closely the current observation matches the recorded treatment stages.

The equipment available for assessment also varies. Appraisers may have color images and specimen records but lack the equipment to acquire point clouds. Paired scans can be collected during model development so that assessment can use the images and records available at the site. We evaluate this setup by comparing two training configurations on the same images and structured data at inference.

\begin{figure*}[t]
\centering
\includegraphics[width=\textwidth]{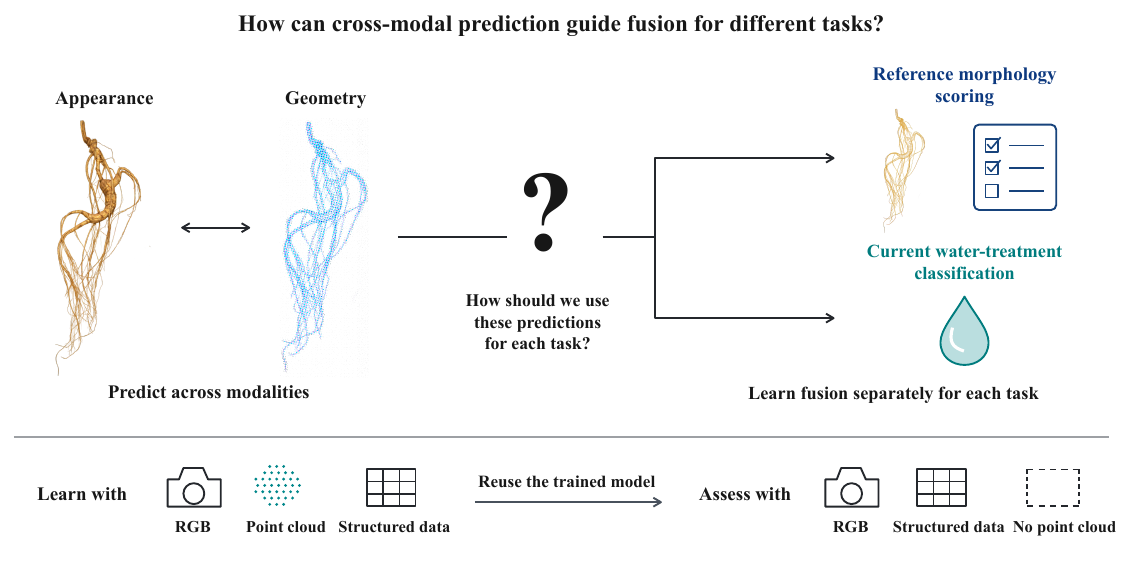}
\caption{From cross-modal prediction to task-specific fusion. The specimen image, point cloud, and skeleton illustrate appearance, geometry, and root morphology, respectively. We use predictions between appearance and geometry to guide evidence selection for reference morphology scoring and current water-treatment classification. We train with images, point clouds, and structured data. At inference without point clouds, the trained model uses images and structured data. We used Images 2.6 (OpenAI) to assist with drafting the schematic and reviewed and edited the final illustration.}
\label{fig:problem}
\end{figure*}

Cross-modal prediction relates the representations of different inputs \cite{baltrusaitis2019,m3jepa2025}. Dufumier et al. show that the information needed from different modalities depends on the task \cite{comm2025}. We test whether prediction cues yield larger gains with separate feature weights for each task. We also test what a model trained with paired point clouds can predict from images and structured data (Figure~\ref{fig:problem}).

We introduce BioCL-MP for assessment with and without point clouds. Given paired visual observations, we predict the global representation of each modality from the other. We compare each prediction with local features using cosine distance and call these distances prediction cues. Each task uses the cues and feature content to learn its own fusion weights. We call this weighting operation a task selector. We train the visual projections, predictors, and selectors with paired observations and the two task labels. When point clouds are unavailable, we keep the trained image projection and selectors and recompute fusion weights over images and structured data.

We evaluate BioCL-MP on 421 wild ginseng roots across 20 random seeds. Prediction cues improve both tasks more with task-specific weights than with shared weights. We observe this pattern when we split the data by root and when we reserve entire experimental groups for testing. Under the root-based split, we compare BioCL-MP trained with point clouds against a model trained on images and structured data. Both use images and structured data at inference. In this comparison, BioCL-MP has 3.27\% lower morphology-scoring MAE and 10.00 percentage points higher probability-based balanced accuracy. With matched complete inputs, BioCL-MP has better mean results on both metrics than four adapted published methods.

We make three contributions:
\begin{itemize}
\item We show that prediction cues are more useful with task-specific weights and use pairing controls to test the role of correspondence within each root.
\item We develop BioCL-MP to weight local visual features and individual structured fields separately for each task, using feature content and prediction cues.
\item We use a model trained with paired point clouds to assess roots from images and structured data. We evaluate both input settings on the same roots.
\end{itemize}

The project repository for the data underlying the tables and quantitative figures and for the core implementation of BioCL-MP is \url{https://github.com/Yulu-Wang-ZJU/BioCL-MP}.

\section{Related work}
\label{sec:related}
\subsection{Learning-based assessment of plant specimens}
Researchers use visual and spectral observations to assess different aspects of plant specimens. In plant phenotyping, they learn image features to measure visible traits and identify stress responses \cite{ubbens2017,singh2018}. Li et al. train an improved ConvNeXt model on white-ginseng images with expert-confirmed grades \cite{ginsenggrading2023}. Blok et al. reconstruct potato shapes from color and depth images and estimate tuber volume from the reconstructed geometry \cite{potato2025}. Zhang et al. use hyperspectral images to estimate moisture content in thermally processed ginseng \cite{ginsenghsi2024}. Our two assessment tasks share the same observations. We use them to score reference morphology and identify the current water treatment.

Researchers also combine images with structured records. Huang et al. review approaches that integrate medical images with electronic health records \cite{clinicalfusion2020}. In DAFT, Wolf et al. use image and tabular information to adjust image feature maps \cite{daft2022}. Wang et al. combine physiological signals with metadata from different sources in BioCross \cite{biocross2025}.

\subsection{Learning with missing modalities}
Missing observations and changes in input quality pose distinct problems for multimodal fusion \cite{lowquality2026}. Researchers handle missing inputs by adapting prediction to the available observations or inferring features for the missing modalities. Havaei et al. aggregate embeddings from the available modalities in HeMIS \cite{hemis2016}. Choi and Lee design EmbraceNet to fuse observations when some inputs are missing \cite{embrace2019}. Ma et al. train SMIL to handle incomplete modalities during both training and testing \cite{smil2021}. Wang et al. model shared and modality-specific features separately in ShaSpec \cite{shaspec2023}. Ma et al. also train models with complete and masked inputs \cite{ma2022missing}, and Lee et al. learn prompts for different combinations of missing inputs \cite{lee2023missingprompts}.

Paired training observations also let researchers improve prediction from fewer inputs. Ngiam et al. demonstrate this approach in audiovisual representation learning \cite{ngiam2011}. Hoffman et al. train an RGB branch to mimic depth features and combine its output with RGB features when depth is unavailable \cite{hoffman2016hallucination}. Liu et al. map visual and acoustic features toward text representations for sentiment analysis with missing modalities \cite{mtmsa2024}. Sui et al. use cross-modal distillation between RGB images and point clouds for industrial inspection \cite{cmdiad2026}. We train with complete inputs and reuse the trained selectors over images and structured data when point clouds are unavailable.

Assran et al. introduce I-JEPA to predict representations of target image regions from a context region within the same image \cite{ijepa2023}. Lei et al. use M3-JEPA to map representations between modalities and align them in the resulting feature space \cite{m3jepa2025}. Costanzino et al. learn mappings between image and point-cloud features and use differences between predictions and observations to detect anomalies \cite{cfm2024}. For wild ginseng assessment, each task learns how to use those differences to weight features.

\subsection{Task-specific multimodal fusion}
Researchers model interactions across modalities through feature products, attention, or feature modulation. Zadeh et al. combine features from individual modalities through tensor products \cite{tfn2017}, and Liu et al. reduce the computational cost using low-rank factors \cite{lmf2018}. Tsai et al. use cross-modal attention to relate unaligned sequences \cite{mult2019}. Joze et al. use information from multiple modalities to adjust feature channels within each stream \cite{mmtm2020}.

Liang et al. introduce FactorCL to learn both information shared across modalities and task-relevant information available in one modality \cite{factorcl2023}. Dufumier et al. use CoMM to learn a joint representation that captures information available only when modalities are combined, which they call synergy \cite{comm2025}. Researchers also account for disagreement between modalities. Zhao et al. use an estimate of cross-modal ambiguity to adjust interactions in sentiment analysis \cite{rma2025}. Yao et al. separate shared and modality-specific features and learn disease-dependent modality weights in DrFuse \cite{drfuse2024}. In our assessment tasks, we use task labels to learn how each task uses differences between predicted and observed features.

Task-specific selection also relates to how researchers share information across tasks. Misra et al. combine activations from different task networks through learned cross-stitch units \cite{crossstitch2016}. Ruder et al. learn which layers and representation subspaces to share \cite{sluice2019}. Liu et al. learn attention masks that select features from a shared network for each task \cite{mtan2019}.

In MMoE, Ma et al. use a separate gate for each task to weight the outputs of shared subnetworks \cite{mmoe2018}. Kim and Choi use a learned query for each task to weight modality features in PRISM-MTL \cite{prismmtl2026}. In BioCL-MP, each query weights individual visual features and structured fields. The selector uses the feature content and, for each visual feature, its cosine distance from the cross-modal prediction.

\section{Problem formulation}
\label{sec:problem}
We index each wild ginseng root by $i$ and its acquisitions by $s$. For each acquisition, we collect color images $I_i^s$ and point-cloud observations $P_i^s$ from the front and back of the root. We pair the visual observations and record current weight, age group, and origin in the structured data $m_i^s$. With all three modalities available, we write the input as $x_i^s=(I_i^s,P_i^s,m_i^s)$.

We jointly predict a reference morphology score and the current water-treatment category. For morphology scoring, $S_i^{\mathrm{ref}}$ denotes the composite morphology score recorded for the initial acquisition of root $i$ after drying, before water treatment. We use this score as the target for subsequent acquisitions of the same root. For treatment classification, $c_i^s\in\{0,1,2\}$ identifies the recorded treatment stage at a subsequent acquisition $s$. We learn a predictor $F_\theta$ with parameters $\theta$ and write its two outputs as $(\widehat S_i^s,\boldsymbol p_i^s)=F_\theta(x_i^s)$. The score $\widehat S_i^s$ estimates $S_i^{\mathrm{ref}}$, and $\boldsymbol p_i^s$ gives the probabilities of the three treatment categories.

We train the predictor with all three modalities and supervise it with reference scores and treatment labels. At inference, we use either the complete input $x_i^s$ or $x_{i,\mathrm{miss}}^s=(I_i^s,m_i^s)$ when point clouds are unavailable. In the latter case, $(\widehat S_i^s,\boldsymbol p_i^s)=F_\theta(x_{i,\mathrm{miss}}^s)$. Both settings use the parameters learned with complete inputs. To evaluate prediction on new roots, we assign all acquisitions of each root to the same data partition.

\section{The BioCL-MP framework}
\label{sec:method}
\begin{figure*}[t]
\centering
\includegraphics[width=\textwidth]{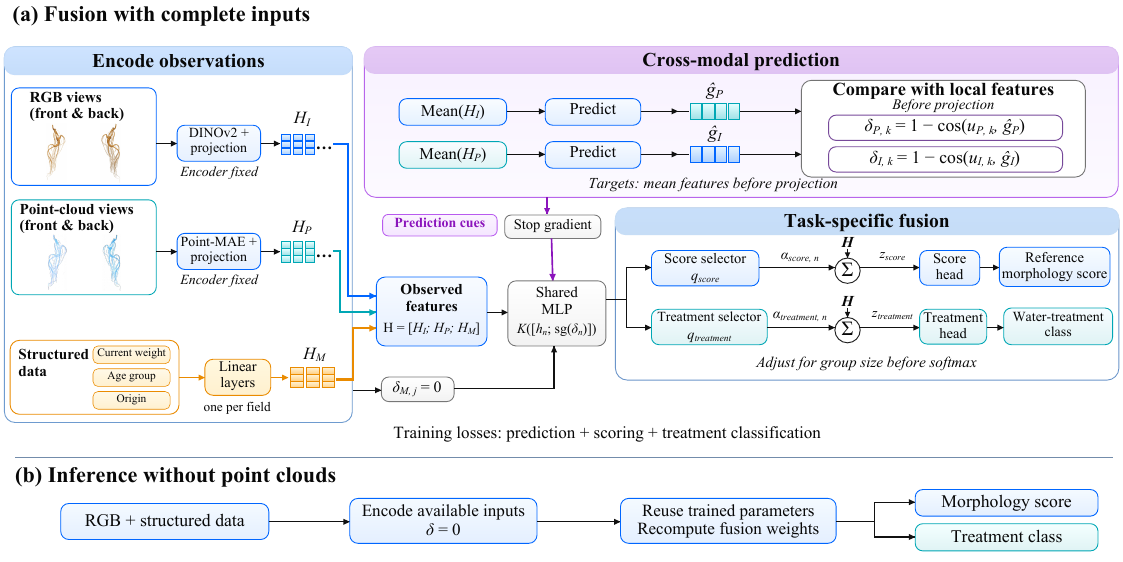}
\caption{BioCL-MP with complete and missing inputs. (a) The input boxes show front and back RGB photographs and their corresponding point-cloud views. We predict global encoder features across visual modalities and compare the predictions with local features before projection. We use the resulting cosine distances as prediction cues. The shared multilayer perceptron (MLP) receives the cues with gradients blocked. Each task uses its own query to weight the observed content features and produce its output. We train with prediction, scoring, and classification losses. (b) Without point clouds, we set the cues to zero and recompute fusion weights over image and structured features using the trained parameters. We used Images 2.6 (OpenAI) to assist with drafting the schematic and reviewed and edited the final illustration.}
\label{fig:framework}
\end{figure*}

We encode the visual observations and structured fields. From each visual modality, we predict a global representation of the other. We compute the cosine distance from that prediction to each local feature of the target modality. We learn separate fusion weights for the two tasks using these distances and the feature content.
Figure~\ref{fig:framework} shows the computation with complete inputs and the inference path without point clouds.

\subsection{Encoding visual features and structured fields}
We retain local visual features so each task can weight regions separately. We omit the root and acquisition indices below. We use DINOv2 for images and Point-MAE for point clouds to extract features $u_{a,k}\in\mathbb R^D$, where $a\in\{I,P\}$ denotes the modality and $D=384$ \cite{dinov2,pointmae}. We keep the parameters of both encoders fixed. Concatenating the front and back views gives $L_I=32$ image features and $L_P=128$ point-cloud features. For fusion, we project each feature to $h_{a,k}=E_a(u_{a,k})\in\mathbb R^d$, with $d=64$. Each projection applies a linear layer, layer normalization across feature coordinates, and a Gaussian error linear unit (GELU).

We encode current weight, age group, and origin separately so each task can weight each field. We standardize their numerical encodings using training statistics, with equal total weight per root. A separate linear layer maps each field $j$ to $h_{M,j}\in\mathbb R^d$. We group the projected visual features as $H_I=(h_{I,k})_{k=1}^{L_I}$ and $H_P=(h_{P,k})_{k=1}^{L_P}$ and the field features as $H_M=(h_{M,j})_{j=1}^{3}$. Both task selectors receive $H=[H_I;H_P;H_M]$. The semicolons denote concatenation along the sequence dimension.

\subsection{Predicting visual representations in both directions}
We average the projected features of each modality to obtain $\bar h_a=L_a^{-1}\sum_k h_{a,k}$. We map each mean to a prediction of the other modality's global representation. The two predictions are $\widehat g_P=f_{I\to P}(\bar h_I)$ and $\widehat g_I=f_{P\to I}(\bar h_P)$. Each predictor uses two linear layers with a GELU activation between them and outputs a $D$-dimensional vector. We supervise the predictions with the means of the original encoder features, $g_a=L_a^{-1}\sum_k u_{a,k}$, from the same acquisition.

With both visual modalities available, we compare each prediction with local features from the target encoder before projection. The prediction cues are cosine distances $\delta_{I,k}=1-\cos(u_{I,k},\widehat g_I)$ and $\delta_{P,k}=1-\cos(u_{P,k},\widehat g_P)$. Here, $\cos(u,v)$ is the inner product after normalizing both vectors to unit length. A larger distance means the local feature is less similar to the prediction from the other modality. We set $\delta_{M,j}=0$ for structured fields and supply each cue alongside its corresponding content feature $h$.

\subsection{Task-specific selection and prediction}
We learn a separate query vector $q_t\in\mathbb R^d$ for each task $t\in\{\mathrm{score},\mathrm{treatment}\}$. For each feature $h_n$ in $H$, we combine its content and cue into a key $k_n=K([h_n;\bar\delta_n])$. The shared multilayer perceptron (MLP) $K$ has two linear layers with a GELU activation between them. Here, $n$ indexes the concatenated features, and $\bar\delta_n=\operatorname{sg}(\delta_n)$. The operator $\operatorname{sg}$ preserves the cue value and blocks gradients through it.

We compute the selection score for task $t$ and feature $n$ as $a_{t,n}=q_t^\top k_n/(\sqrt d\,\tau)-\log N_{b(n)}$. The temperature $\tau$ scales the query--key score, and $N_{b(n)}$ counts the features in the input group containing $h_n$. The five groups are the image sequence, the point-cloud sequence, and the three individual structured fields. Subtracting $\log N_{b(n)}$ gives each group equal total weight when the query--key scores are equal, regardless of its feature count. We obtain fusion weights by applying softmax over all candidate features, $\alpha_{t,n}=\operatorname{softmax}_n(a_{t,n})$. The weighted content is $z_t=\sum_n\alpha_{t,n}h_n$.

The scoring head predicts a standardized score, $\widehat y=G_{\mathrm{score}}(z_{\mathrm{score}})$. We convert it to the original units as $\widehat S=\sigma_S\widehat y+\mu_S$. We give each root equal total weight when computing the training mean $\mu_S$ and standard deviation $\sigma_S$. The treatment head produces three values $\ell=G_{\mathrm{treatment}}(z_{\mathrm{treatment}})$. Applying softmax gives category probabilities $\boldsymbol p=\operatorname{softmax}(\ell)$. Both heads use two-layer MLPs with a GELU activation between the layers.

\subsection{Training the predictors and task selectors}
We use squared error for scoring, $\mathcal L_{\mathrm{score}}=(\widehat y-y)^2$, where $y=(S^{\mathrm{ref}}-\mu_S)/\sigma_S$. For treatment classification, we use cross-entropy, $\mathcal L_{\mathrm{treatment}}=-\log p_c$, where $p_c$ is the probability assigned to the observed category. We train the cross-modal predictors to match the normalized global encoder features. With $\nu(v)=v/\|v\|_2$, the prediction loss is $\mathcal L_{\mathrm{pred}}=\tfrac12\sum_{a\in\{I,P\}}\|\nu(\widehat g_a)-\operatorname{sg}(\nu(g_a))\|_2^2$. We average $\mathcal L=\mathcal L_{\mathrm{score}}+\mathcal L_{\mathrm{treatment}}+\lambda\mathcal L_{\mathrm{pred}}$ over each training batch. In the main configuration, we set $\lambda=1$ and the selection temperature to $\tau=1$.

Each task loss updates its own query and output head. Both task losses also update the shared key network and content projections. The prediction loss updates the cross-modal predictors and visual projections. We block gradients through the cues. Through $K$ and $q_t$, each task learns how to use the cue values. The prediction loss trains the mappings that produce the cues.

\subsection{Inference without point clouds}
When point clouds are unavailable, we use $H_{\mathrm{miss}}=[H_I;H_M]$ and set the prediction cues to zero. We retain the image projection, linear layers for the structured fields, shared key network, task queries, and output heads learned with complete inputs. Using these parameters, we recompute each task's fusion weights over the available features and produce its output.


\section{Experiments}
\label{sec:experiments}
\subsection{Experimental setup}
\label{sec:implementation-settings}
We collected 911 acquisitions from 421 wild ginseng roots. Each root has an initial reference acquisition after drying (E0) and one or two subsequent acquisitions. We record 242 roots in the 15--16-year age group and 179 in the 18--20-year age group. We use the 490 subsequent acquisitions for assessment. They include 109 repeats without added water, 186 after adding a small amount of water, and 195 after adding a larger amount. Each acquisition includes paired color images and point clouds from the front and back, together with current weight, age group, and origin. We link the records by root identifier, acquisition stage, and side. Table~\ref{tab:acquisition_counts} gives the treatment combinations.

We acquire both sides at an integrated station (Figure~\ref{fig:acquisition_station}) equipped with an RGB camera (Hikrobot MV-CU060-10GC), a 3D laser profiler (SinceVision SRI7140), and a non-contact near-infrared moisture analyzer (Optosky GY1000). We spread the fine roots out on a tray to limit occlusion and acquire the front view. We then turn the root over and acquire the back view with the same settings. We record RGB, point-cloud, and moisture data for each side.

Three experts in ginseng assessment independently rated five morphological traits for each root at E0. The traits were the rhizome, adventitious roots, main root body, surface wrinkles, and fine roots. Each expert rated each trait on a scale from 0 to 100 and averaged the five ratings. The composite E0 score was the mean of the three experts' scores. Age group did not enter the calculation. We train the main model on subsequent acquisitions and use each root's composite E0 score directly from the scoring workbook as its morphology target. Table~\ref{tab:reference_scores} summarizes these scores. Table~\ref{tab:ginseng_main} identifies the methods that also use E0 images and point clouds from training roots. Under the applicable institutional requirements, ethical approval was not required for this work.

For treatment classification, we assign labels $c=0,1,2$ to the recorded stages R01 (no spraying), R02 (low-dose spraying), and R03 (high-dose spraying), respectively. Both views of an acquisition share its stage label. In Table~\ref{tab:acquisition_counts}, each root contributes to one treatment combination. For each of the 69 roots observed at both R02 and R03, the scoring target is the same and the treatment labels differ. Section~\ref{sec:paired-observations} compares the paired responses.

For each acquisition, we average the front and back infrared moisture readings, expressed as percentages. For each recorded treatment stage, we report the median and range of these acquisition means. The values are 3.60\% (0.21--6.64\%) for R01, 6.88\% (1.89--12.73\%) for R02, and 8.89\% (4.46--16.34\%) for R03.

\begin{table}[t]
\centering\small
\caption{Roots and subsequent acquisitions by treatment condition. Each root additionally has one initial reference acquisition (E0). R01, R02, and R03 denote subsequent acquisitions with no, low, and high water addition, respectively.}
\label{tab:acquisition_counts}
\begin{tabularx}{\columnwidth}{@{}Xrr@{}}
\toprule
Subsequent stages & Roots & Acquisitions\\
\midrule
R01 & 109 & 109\\
R02 & 117 & 117\\
R03 & 126 & 126\\
R02 and R03 & 69 & 138\\
\midrule
Total & 421 & 490\\
\bottomrule
\end{tabularx}
\end{table}

We use five-fold cross-validation and keep all acquisitions of each root in the same fold \cite{roberts2017}. For each test fold, we train on the other four folds and evaluate on the test fold. We standardize the inputs using statistics from the training roots. For sensitivity analysis, we use one of the four training folds for validation. Within each split design, we use the same fold assignments for training with seeds 0--19.

We defined 45 experimental groups in the acquisition plan using age group, origin, size category, and assigned treatment sequence. In the group-based split, we keep all roots from each group together in one of the five folds. Table~\ref{tab:fold_counts} in \ref{app:implementation} lists the composition of the folds.

We report mean absolute error (MAE) in the original score units and probability-based balanced accuracy (expected BA) for treatment classification. We give each of a root's $n_i$ evaluated acquisitions weight $1/n_i$. Within each treatment class, we take the weighted mean of the probabilities assigned to that class for its acquisitions. We then average the three class means with equal weights. Expected BA uses those probabilities directly, before a class is chosen. For each seed, we pool the predictions from the five test folds before computing both metrics. We report the mean and sample standard deviation across the 20 random seeds.

Within each split, we use approximate paired-seed $t$ intervals to describe differences between repeated fits on the study data. We apply Bonferroni correction across all contrasts and both metrics within each comparison family at a family-wise level of 0.05. We use descriptive 95\% seed-based $t$ intervals for secondary retrieval and paired-observation summaries.

We choose the learning rate by grid search over $\{1\times10^{-4},\,3\times10^{-4},\,5\times10^{-4},\,1\times10^{-3}\}$ using validation data from the outer training partitions. We use the selected rate of $5\times10^{-4}$ for all methods. We train BioCL-MP for 60 epochs with AdamW, which decouples weight decay from the adaptive update. At each epoch, we sample one current acquisition per training root and form batches of up to 32 roots. For each fold and seed, we use the same sampled acquisitions across methods. Each optimization stage of the comparison methods runs for 60 epochs. Table~\ref{tab:training_information} lists those stages for each baseline. The variant that predicts reference representations uses two stages. We evaluate all methods using the parameters obtained at the end of supervised training. \ref{app:implementation} provides preprocessing parameters, network dimensions, and details of baseline training and statistical calculations.

\subsection{Baseline adaptation}
\label{sec:baseline-adaptation}
We adapt CoMM, M3-JEPA, OMIB, and PIReg to the two assessment tasks \cite{comm2025,m3jepa2025,omib2025,pireg2025}. Our fifth adaptation uses a separate query for each task to fuse features, following PRISM-MTL \cite{prismmtl2026}. We also compare feature concatenation, attention-based fusion, and models that use structured data with or without images. In comparisons with complete inputs, the methods receive the same visual encoder features, structured fields, and task labels. We evaluate a further variant that predicts visual representations of the reference acquisition before scoring. This variant and PIReg also use E0 visual observations from training roots.

For the comparison without point clouds under the root-based split, we train BioCL-MP with images, point clouds, and structured data. The I+M model uses the same image encoder, structured-data processing, selector architecture, and task heads. We train I+M on images and structured data using the scoring and classification losses. The I+M architecture omits the point-cloud branch and cross-modal predictors. For the I+M comparator, we retain the selector's cue inputs and set them to zero during both training and inference. We use the same folds, seeds, and optimization settings for both models and give both images and structured data at inference.

For the baseline adaptations in Table~\ref{tab:training_information}, we average each visual sequence to obtain one 384-dimensional vector per modality. The attention control uses one shared query to fuse the two visual vectors with the separately encoded structured fields. The PRISM-MTL-based comparison uses two task queries for the same inputs. Both use four attention heads and width 64. For the other baselines, we append the three standardized fields to the visual representation before applying separate scoring and classification heads. Each output head has a hidden layer of width 64 with GELU.

\begin{table*}[t]
\centering\small
\caption{Baseline adaptations and optimization stages. We give every method the current RGB and point-cloud features, structured fields, and both task labels. E0 denotes access to the initial images and point clouds from training roots. All methods use the recorded E0 morphology score as a target. Each listed optimization stage lasts 60 epochs.}
\label{tab:training_information}
\begin{tabularx}{\textwidth}{@{}p{0.18\textwidth}Xp{0.06\textwidth}p{0.23\textwidth}@{}}
\toprule
Method & Implemented mechanism & E0 & Optimization stages\\
\midrule
Concatenation & Concatenate the two mean visual features and structured fields & No & Task training\\
Attention control & One learned query shared by both task heads & No & Task training\\
PRISM-MTL-based \cite{prismmtl2026} & A separate attention query for each task & No & Task training\\
CoMM \cite{comm2025} & Contrastive learning of joint and unimodal representations & No & Contrastive pretraining; task training\\
M3-JEPA \cite{m3jepa2025} & Alternating directions with four of twelve predictor networks selected for each input; squared prediction and contrastive losses have equal weights & No & Prediction pretraining; task training\\
OMIB \cite{omib2025} & Neural mutual-information estimates and modality-specific information bottlenecks & No & Information estimation; warm-up; task training\\
PIReg \cite{pireg2025} & A teacher trained on E0 features and a student trained on current observations & Yes & Teacher training; student training; task training\\
DG-MVL \cite{dgmvl2025} & Common and modality-specific features with reconstruction and divergence objectives & No & Joint representation and task training\\
\bottomrule
\end{tabularx}
\end{table*}

\subsection{Assessment with complete and missing inputs}
\label{sec:ginseng-main}

With matched complete inputs under the root-based split, BioCL-MP has lower mean scoring MAE and higher mean expected BA than CoMM, M3-JEPA, OMIB, and PRISM-MTL-based fusion (Table~\ref{tab:ginseng_main}, first block). PIReg is the fifth published baseline in the paired-comparison family (Table~\ref{tab:comparison_families}). It uses extra E0 observations from training roots and appears in the separate reference-observation block of Table~\ref{tab:ginseng_main}. BioCL-MP achieves an MAE of 0.665 and an expected BA of 66.09\%. Relative to PRISM-MTL-based fusion, we observe a 14.39\% reduction in MAE and an 11.26 percentage-point gain in expected BA. The adjusted intervals for both paired differences exclude zero. BioCL-MP also improves both metrics over DG-MVL \cite{dgmvl2025} (Tables~\ref{tab:selection_controls} and~\ref{tab:additional_contrasts}).

Under the root-based split, both models receive images and structured data at inference. BioCL-MP, trained with point clouds, reaches an MAE of 0.699 and an expected BA of 62.60\%. Compared with the I+M model trained on images and structured data, its MAE is 3.27\% lower and its expected BA is 10.00 percentage points higher. We calculate relative MAE reductions from unrounded model means, using the comparator's MAE as the denominator. Section~\ref{sec:cost} reports the processing costs.

Under the root-based split, we compare a model that uses current weight with one that also uses age group and origin. Adding those two fields lowers MAE by 0.319 and raises expected BA by 4.90 percentage points (Tables~\ref{tab:ginseng_main}, \ref{tab:selection_controls}, and~\ref{tab:additional_contrasts}).

We also test a BioCL-MP variant trained with additional reference acquisitions. It predicts reference features for scoring (Table~\ref{tab:ginseng_main}). Relative to the control with the same reference supervision and direct scoring (\ref{app:implementation}), the variant reduces MAE by 0.165 and increases expected BA by 19.47 percentage points. Compared with the main BioCL-MP configuration, the variant reduces MAE by 0.046 [0.030, 0.061]. Its expected BA difference is $-0.39$ [$-1.04$, 0.25] percentage points, with the interval spanning zero.

\begin{table*}[t]
\centering\small
\caption{Reference morphology scoring and water-treatment classification under the root-based split. Values are means and sample standard deviations across 20 seeds. Expected BA is probability-based balanced accuracy. The first block compares models with matched complete inputs. The reference-observation block separately compares models using extra training-root E0 observations. Bold values indicate the best mean within each block.}
\label{tab:ginseng_main}
\setlength{\tabcolsep}{4pt}
\renewcommand{\arraystretch}{1.12}
\begin{tabularx}{\textwidth}{@{}Xcccrr@{}}
\toprule
Method & \shortstack{Training\\modalities} & \shortstack{Inference\\modalities} & \shortstack{Extra reference\\observations} & MAE$\downarrow$ & Expected BA (\%)$\uparrow$\\
\midrule
\multicolumn{6}{l}{\textit{Complete inputs at inference}}\\
Concatenation & I+P+M & I+P+M & No & $0.758 \pm 0.018$ & $48.09 \pm 1.06$\\
Attention fusion & I+P+M & I+P+M & No & $0.778 \pm 0.022$ & $52.00 \pm 2.41$\\
CoMM & I+P+M & I+P+M & No & $0.839 \pm 0.033$ & $50.03 \pm 2.09$\\
M3-JEPA & I+P+M & I+P+M & No & $0.856 \pm 0.007$ & $48.23 \pm 2.62$\\
OMIB & I+P+M & I+P+M & No & $1.024 \pm 0.025$ & $50.45 \pm 1.07$\\
PRISM-MTL-based fusion & I+P+M & I+P+M & No & $0.776 \pm 0.002$ & $54.82 \pm 2.29$\\
BioCL-MP & I+P+M & I+P+M & No & $\mathbf{0.665 \pm 0.037}$ & $\mathbf{66.09 \pm 4.77}$\\
\midrule
\multicolumn{6}{l}{\textit{Reduced inputs at inference}}\\
Structured data & M & M & No & $0.743 \pm 0.001$ & $40.17 \pm 2.85$\\
Images and structured data & I+M & I+M & No & $0.723 \pm 0.018$ & $52.60 \pm 2.16$\\
BioCL-MP without point clouds & I+P+M & I+M & No & $\mathbf{0.699 \pm 0.017}$ & $\mathbf{62.60 \pm 3.58}$\\
\midrule
\multicolumn{6}{l}{\textit{Additional reference observations during training}}\\
PIReg & I+P+M & I+P+M & Yes & $0.817 \pm 0.012$ & $53.66 \pm 0.43$\\
BioCL-MP with reference prediction & I+P+M & I+P+M & Yes & $\mathbf{0.619 \pm 0.034}$ & $\mathbf{65.69 \pm 4.87}$\\
\bottomrule
\end{tabularx}
\par\smallskip
{\footnotesize\raggedright I denotes color images, P denotes point clouds, and M denotes current weight, age group, and origin. Extra reference observations are visual acquisitions from training roots under the reference condition. BioCL-MP without point clouds uses the complete-input training configuration. Compared with the I+M model, its paired MAE reduction is 0.024 [0.012, 0.035] and its expected BA gain is 10.00 [7.40, 12.60] percentage points. The intervals use Bonferroni correction across the three input comparisons and both metrics.\par}
\end{table*}

\subsection{Prediction cues and task-specific selection}
\label{sec:prediction-selection}
\begin{figure*}[!t]
\centering
\includegraphics[width=0.93\textwidth]{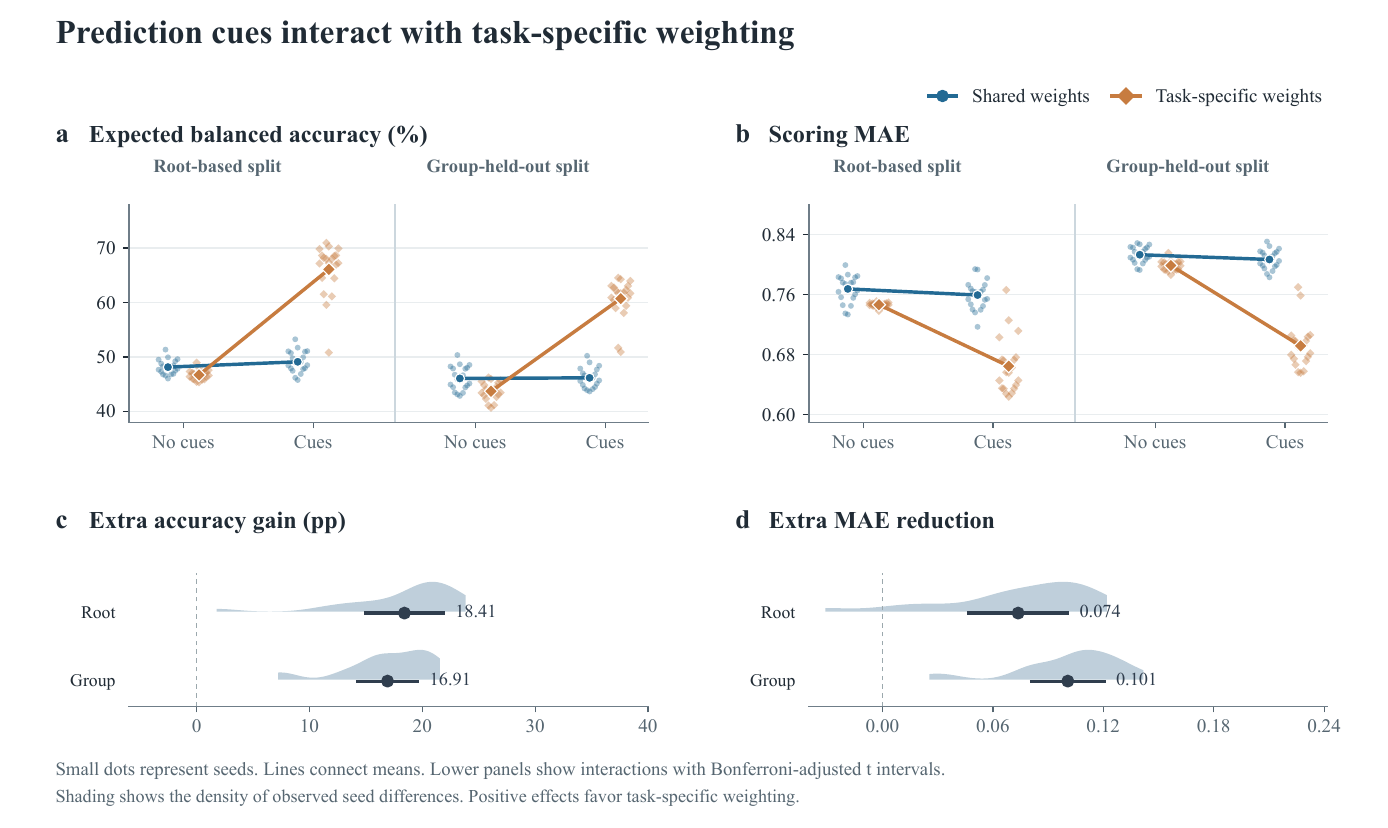}
\caption{Prediction cues and task-specific selection. (a, b) Small markers show results for individual seeds, and lines join the configuration means across 20 seeds. Both tasks use the same fusion weights in the shared condition and their own weights in the task-specific condition. We test each condition with and without prediction cues, retaining cross-modal prediction training in all four configurations. (c, d) The interaction subtracts the cue gain with shared weights from the cue gain with task-specific weights. Dark points and bars show mean paired gains and Bonferroni-adjusted seed-based $t$ intervals. Shaded half violins show the density of the observed paired-seed differences, using the DABEST plotting function~\cite{ho2019estimation}. Positive gains indicate lower scoring MAE or higher expected balanced accuracy. pp denotes percentage points.}
\label{fig:selection}
\end{figure*}

We compare two ways to compute fusion weights with complete inputs (Figure~\ref{fig:selection}). Shared selection uses one learned query to produce a set of weights for both tasks. Task-specific selection uses a separate query for each task. For each choice, we pass the prediction cues to the selector or supply a zero in each cue input slot. We train the four configurations separately on the same folds and with the same seeds. All four retain the cross-modal prediction loss. Adding cues under shared selection reduces MAE by 0.008 and increases expected BA by 0.98 percentage points. With task-specific selection, the gains are 0.082 and 19.39 percentage points. The difference between the cue gains is 0.074 [0.046, 0.101] for MAE and 18.41 [14.83, 22.00] percentage points for expected BA. Both adjusted intervals exclude zero.

To test the contribution of prediction training, we use task-specific selection in both configurations and turn off the cues. Adding the cross-modal prediction loss reduces MAE by 0.020 and improves expected BA by 2.57 percentage points. Figure~\ref{fig:selection_contrasts} gives the adjusted paired intervals, and Table~\ref{tab:selection_controls} reports the control results.

We compare BioCL-MP with two controls that weight modality averages and retain cross-modal prediction training (Table~\ref{tab:selection_controls}). The task-specific control averages features and cues within each modality. Relative to that control, BioCL-MP reduces MAE by 0.088 and increases expected BA by 18.26 percentage points. Relative to the control that uses shared weights over modality averages, the gains are 0.095 for MAE and 18.86 percentage points for expected BA. Table~\ref{tab:additional_contrasts} reports paired intervals for shared modality weighting, concatenation, and attention.

\begin{figure}[!t]
\centering
\includegraphics[width=\columnwidth]{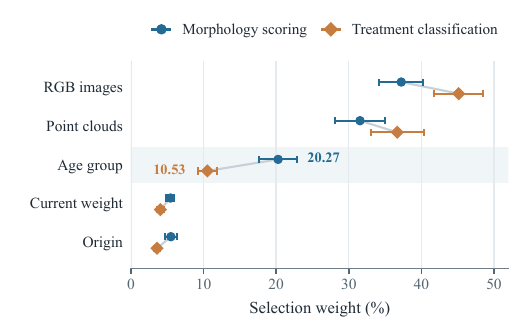}
\caption{Mean selection weight by input source and task under the root-based split. Points and bars show means and sample standard deviations across 20 seeds. Table~\ref{tab:source_weights} gives the exact values.}
\label{fig:source_weights}
\end{figure}

Under the root-based split, both tasks give images the largest mean weight, followed by point clouds (Figure~\ref{fig:source_weights}). The scoring task gives age group more weight than the treatment task does.

\begin{table*}[t]
\centering\small
\caption{Controls for prediction, fusion, and input availability. Values are means and sample standard deviations across 20 seeds. Inputs are complete unless indicated otherwise.}
\label{tab:selection_controls}
\begin{tabularx}{\textwidth}{@{}Xlrr@{}}
\toprule
Configuration & Cues / inputs & MAE$\downarrow$ & Expected BA (\%)$\uparrow$\\
\midrule
\multicolumn{4}{l}{\textit{Root-based split: controls with task-specific selection}}\\
Without prediction loss & No cues & $0.767 \pm 0.015$ & $44.13 \pm 1.84$\\
One averaged feature per modality & Averaged cues & $0.753 \pm 0.005$ & $47.82 \pm 1.83$\\
Prediction targets from another root during training & Cues from current-root inputs & $0.747 \pm 0.009$ & $46.41 \pm 2.52$\\
\midrule
\multicolumn{4}{l}{\textit{Root-based split: identical visual projections and predictors, with parameters unchanged}}\\
Task-specific selection & No cues & $0.747 \pm 0.003$ & $46.70 \pm 0.87$\\
Task-specific selection & Mean-prediction cues & $0.734 \pm 0.011$ & $47.76 \pm 1.60$\\
Task-specific selection & Same-root cues & $0.669 \pm 0.038$ & $65.66 \pm 4.68$\\
\midrule
\multicolumn{4}{l}{\textit{Group-based split: prediction training and reduced inputs}}\\
Task-specific selection, no cues or prediction loss & I+P+M & $0.830 \pm 0.020$ & $42.41 \pm 1.63$\\
BioCL-MP without point clouds & I+M & $0.740 \pm 0.014$ & $57.33 \pm 2.85$\\
Structured-data model & M & $0.799 \pm 0.008$ & $37.76 \pm 1.49$\\
\midrule
\multicolumn{4}{l}{\textit{Root-based split: additional fusion, input, and reference controls}}\\
Shared modality weighting & I+P+M & $0.760 \pm 0.010$ & $47.22 \pm 1.01$\\
DG-MVL & I+P+M & $0.776 \pm 0.010$ & $49.68 \pm 3.26$\\
Weight alone & Weight & $1.062 \pm 0.001$ & $35.27 \pm 0.59$\\
Auxiliary reference loss & I+P+M & $0.785 \pm 0.023$ & $46.22 \pm 2.62$\\
\bottomrule
\end{tabularx}
\par\smallskip
{\footnotesize\raggedright I denotes images, P denotes point clouds, and M denotes current weight, age group, and origin. For the control with one average per modality, we average both features and cues, including those of the structured fields. BioCL-MP without point clouds uses the model trained with complete inputs. The control with an auxiliary reference loss also uses visual acquisitions from training roots under the reference condition.\par}
\end{table*}

\begin{table*}[t]
\centering\small
\caption{Additional paired comparisons under the root-based split. Positive values favor the first configuration named in each comparison. We apply Bonferroni correction to the paired-seed $t$ intervals across both metrics and all contrasts in the corresponding family (Table~\ref{tab:comparison_families}).}
\label{tab:additional_contrasts}
\begin{tabularx}{\textwidth}{@{}Xrr@{}}
\toprule
Comparison & MAE reduction [interval] & Expected BA gain (pp) [interval]\\
\midrule
\multicolumn{3}{l}{\textit{Fusion and feature selection}}\\
BioCL-MP vs. concatenation & $0.093$ [$0.062$, $0.125$] & $18.00$ [$14.61$, $21.39$]\\
BioCL-MP vs. attention fusion & $0.113$ [$0.081$, $0.144$] & $14.09$ [$10.25$, $17.93$]\\
BioCL-MP vs. DG-MVL & $0.112$ [$0.083$, $0.141$] & $16.41$ [$12.17$, $20.64$]\\
BioCL-MP vs. shared modality weighting & $0.095$ [$0.067$, $0.124$] & $18.86$ [$15.61$, $22.11$]\\
\midrule
\multicolumn{3}{l}{\textit{Structured inputs}}\\
Structured data vs. weight alone & $0.319$ [$0.318$, $0.320$] & $4.90$ [$2.72$, $7.08$]\\
\midrule
\multicolumn{3}{l}{\textit{Reference supervision}}\\
Scoring from predicted reference features vs. BioCL-MP & $0.046$ [$0.030$, $0.061$] & $-0.39$ [$-1.04$, $0.25$]\\
Scoring from predicted reference features vs. auxiliary reference loss & $0.165$ [$0.139$, $0.191$] & $19.47$ [$16.40$, $22.55$]\\
\bottomrule
\end{tabularx}
\end{table*}

\subsection{Using correspondence within each root}
\label{sec:root-correspondence}
\begin{figure*}[t]
\centering
\includegraphics[width=0.90\textwidth]{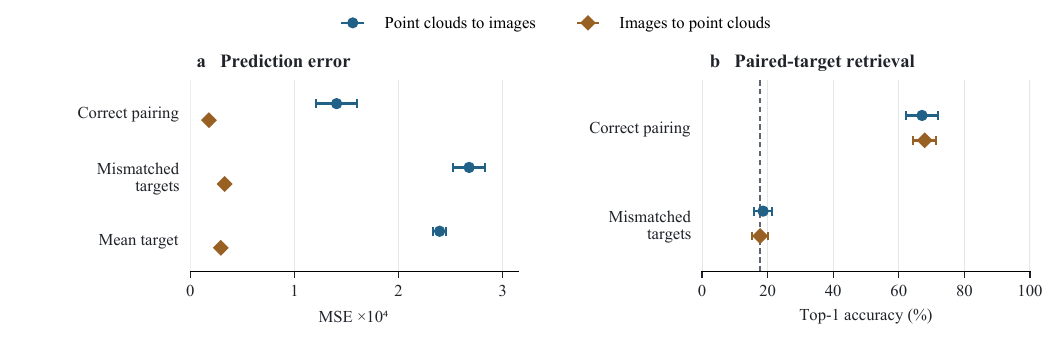}
\caption{Correspondence under the root-based split. (a) Mean squared error (MSE) across 384 normalized feature coordinates. (b) Top-1 retrieval of the paired target among candidates with the same treatment category, size category, and test fold. The dashed line marks the random-choice reference of 17.77\%. Points and error bars show means and sample standard deviations across 20 seeds.}
\label{fig:correspondence}
\end{figure*}

Prediction error is lower in both directions when we train with correctly paired targets. Mismatched training targets and a constant mean target both give higher errors (Figure~\ref{fig:correspondence}). For retrieval, candidate targets share the query's treatment category, size category, and test fold. Paired-target retrieval reaches 67.07\% from point clouds to images and 67.88\% from images to point clouds, with a random-choice reference of 17.77\%. We evaluate prediction error on 421 roots and retrieval on 417 roots.

Compared with mismatched targets, correctly paired targets improve retrieval by 48.45 [46.19, 50.71] percentage points from point clouds to images and 50.16 [47.81, 52.51] points in the other direction. These are descriptive 95\% paired-seed intervals. \ref{app:implementation} describes the reference metrics.

In the mismatched-target control, we use a representation from another training root under the same acquisition condition as the prediction target. We keep the original assessment inputs and task labels. Correct pairing reduces MAE by 0.083 and increases expected BA by 19.67 percentage points relative to this control (Figure~\ref{fig:selection_contrasts}).

We keep the visual projections and cross-modal predictors fixed when testing which predictions should supply cues. We use predictions for the current root, averages over training roots, or no cues. With predictions for the current root, MAE decreases by 0.078 and expected BA rises by 18.96 percentage points relative to using no cues. The corresponding gains over cues from the averaged predictions are 0.065 and 17.90 percentage points (Figure~\ref{fig:selection_contrasts}).

\subsection{Assessment across groups and acquisition conditions}
\label{sec:group-evaluation}
When we hold out entire experimental groups, BioCL-MP with complete inputs has a MAE of 0.692 and expected BA of 60.72\% (Figure~\ref{fig:selection}). When the trained model runs without point clouds, the corresponding values are 0.740 and 57.33\% (Table~\ref{tab:selection_controls}). The matched I+M comparison in Table~\ref{tab:ginseng_main} uses the root-based split.

With complete inputs, prediction cues also help more under task-specific selection when we hold out experimental groups. The additional gains over shared selection are 0.101 [0.080, 0.121] for MAE and 16.91 [14.10, 19.73] percentage points for expected BA. Both adjusted seed-based intervals exclude zero.

Table~\ref{tab:condition_performance} reports performance by water treatment, age group, and recorded origin. Figure~\ref{fig:condition_performance} compares the two splits within each subset. Across age and origin subsets, scoring MAE ranges from 0.652 to 0.680 under the root-based split and from 0.671 to 0.716 under the group-based split. Under the group-based split, expected accuracy ranges from 56.91\% to 62.84\% across the three treatment classes.

\begin{table*}[t]
\centering\small
\caption{BioCL-MP performance with complete inputs across subsets. We report means and sample standard deviations across 20 seeds. For MAE, each acquisition is weighted by the inverse of its root's acquisition count within the subset. Expected accuracy (Exp. acc.) averages the probabilities assigned to the true class within each subset using the acquisition weights from the full evaluation set. Both splits use the same set of roots. Roots observed at both low and high doses contribute to both treatment rows.}
\label{tab:condition_performance}
\begin{tabularx}{\textwidth}{@{}Xrrrrrr@{}}
\toprule
& & & \multicolumn{2}{c}{Root-based split} & \multicolumn{2}{c}{Group-based split}\\
\cmidrule(lr){4-5}\cmidrule(l){6-7}
Subset & Roots & Acquisitions & MAE$\downarrow$ & Exp. acc. (\%)$\uparrow$ & MAE$\downarrow$ & Exp. acc. (\%)$\uparrow$\\
\midrule
No spraying (R01) & 109 & 109 & $0.644 \pm 0.035$ & $62.49 \pm 4.87$ & $0.688 \pm 0.030$ & $56.91 \pm 3.73$\\
Low-dose spraying (R02) & 186 & 186 & $0.669 \pm 0.039$ & $68.51 \pm 4.68$ & $0.677 \pm 0.033$ & $62.84 \pm 3.75$\\
High-dose spraying (R03) & 195 & 195 & $0.661 \pm 0.040$ & $67.25 \pm 4.85$ & $0.685 \pm 0.030$ & $62.39 \pm 3.55$\\
\midrule
Age 15--16 years & 242 & 279 & $0.672 \pm 0.038$ & $66.51 \pm 4.81$ & $0.683 \pm 0.030$ & $60.83 \pm 3.76$\\
Age 18--20 years & 179 & 211 & $0.655 \pm 0.038$ & $66.43 \pm 4.73$ & $0.704 \pm 0.032$ & $61.55 \pm 3.49$\\
\midrule
Origin A & 193 & 225 & $0.680 \pm 0.038$ & $66.73 \pm 4.81$ & $0.716 \pm 0.032$ & $61.70 \pm 3.49$\\
Origin B & 228 & 265 & $0.652 \pm 0.037$ & $66.26 \pm 4.75$ & $0.671 \pm 0.029$ & $60.66 \pm 3.79$\\
\bottomrule
\end{tabularx}
\end{table*}

We compare BioCL-MP with two controls. One predicts from specimen and acquisition records, using age group, size category, origin, experimental-group identifier, and acquisition date. The other predicts from color statistics outside the specimen tray. In both controls, we use a regularized linear model for scoring and a logistic classifier for treatment. \ref{app:implementation} specifies the encoding, feature extraction, and regularization settings.

With complete inputs, BioCL-MP has lower scoring MAE and higher expected BA than both controls under both splits (Table~\ref{tab:acquisition_controls}). Under the group-based split, expected BA is 60.72\% for BioCL-MP, 39.01\% for specimen and acquisition records, and 35.24\% for background color statistics. The respective MAEs are 0.692, 0.823, and 1.192.

\begin{table*}[t]
\centering\small
\caption{Acquisition controls on 421 roots. For each split, we compute the metrics from pooled test-fold predictions. Values are means across 20 seeds for each model.}
\label{tab:acquisition_controls}
\begin{tabularx}{\textwidth}{@{}Xrrrr@{}}
\toprule
& \multicolumn{2}{c}{Root-based split} & \multicolumn{2}{c}{Group-based split}\\
\cmidrule(lr){2-3}\cmidrule(l){4-5}
Input & MAE$\downarrow$ & Expected BA (\%)$\uparrow$ & MAE$\downarrow$ & Expected BA (\%)$\uparrow$\\
\midrule
Specimen and acquisition information & 0.707 & 43.18 & 0.823 & 39.01\\
Background color statistics & 1.008 & 37.09 & 1.192 & 35.24\\
BioCL-MP: complete inputs & 0.665 & 66.09 & 0.692 & 60.72\\
\bottomrule
\end{tabularx}
\end{table*}

\subsection{Responses within the same root}
\label{sec:paired-observations}
\begin{figure*}[t]
\centering
\includegraphics[width=0.89\textwidth]{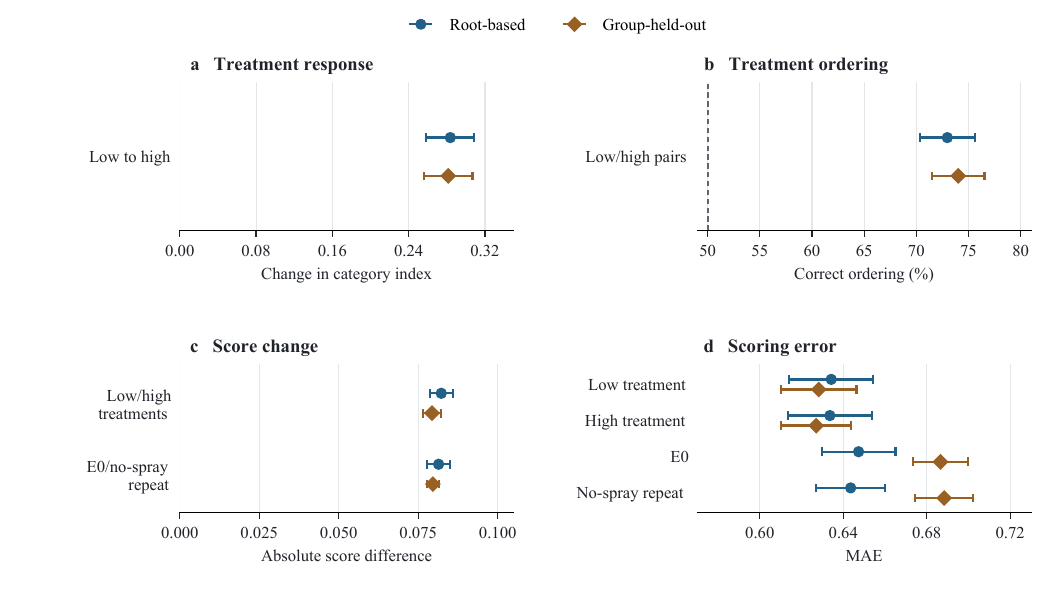}
\caption{Paired responses with complete inputs. (a--b) We compare low and high treatments for 69 roots from 12 groups. The dashed line in (b) marks 50\% correct ordering. (c--d) We show score changes and MAE for these pairs and for 109 roots from 10 groups acquired at E0 and again without spraying. Points show means and descriptive 95\% $t$ intervals across 20 random seeds.}
\label{fig:paired_treatment}
\end{figure*}

We summarize responses for the 69 roots observed under both low and high water treatment. The category index is $u=p_1+2p_2$, where $p_1$ and $p_2$ denote the probabilities of low and high treatment. For each pair, we subtract the low-treatment index from the high-treatment index. We also report how often the index is larger for the high-treatment acquisition, giving half credit for ties. The mean increase and correct ordering are 0.284 and 72.97\% under the root-based split, and 0.281 and 74.02\% under the group-based split (Figure~\ref{fig:paired_treatment}).

For the same pairs, we compute MAE against the shared reference score and take the absolute difference between the two predicted scores. We also evaluate scoring at E0 and at the no-spray repeat in a separate set of 109 roots. Under the root-based split, the mean absolute score change is 0.082 between low and high water treatments and 0.081 between E0 and the no-spray repeat. Figure~\ref{fig:paired_treatment} reports the scoring errors and changes under both splits.

\subsection{Hyperparameter sensitivity}
\label{sec:sensitivity}
\begin{figure*}[t]
\centering
\includegraphics[width=0.90\textwidth]{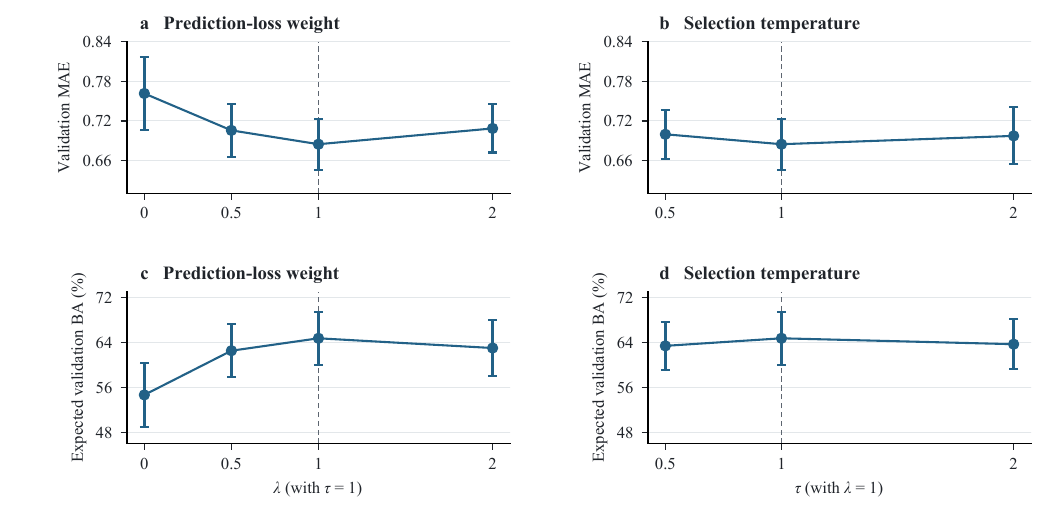}
\caption{Sensitivity with complete inputs on the root-based validation folds. Points and error bars show means and sample standard deviations across 20 seeds. Dashed lines mark the default settings. The $\lambda=1$, $\tau=1$ result is shared between sweeps.}
\label{fig:sensitivity}
\end{figure*}

On the root-based validation folds with complete inputs, we vary prediction-loss weight $\lambda$ and selection temperature $\tau$. In each sweep, we keep the other parameter at 1. Figure~\ref{fig:sensitivity} reports means and sample standard deviations across 20 seeds.

We vary $\lambda$ over $\{0,0.5,1,2\}$ and retain cue computation at $\lambda=0$. At zero weight, the prediction loss supplies no training signal to the predictors, and cue gradients remain blocked. Every positive weight we test gives lower scoring MAE and higher expected BA than the configuration with $\lambda=0$. At $\lambda=1$, the mean MAE is lowest at 0.685 and the expected BA is highest at 64.76\%. At $\lambda=0$, the corresponding values are 0.762 and 54.68\%.

With $\lambda=1$, we test selection temperatures in $\{0.5,1,2\}$. The temperature rescales the query--key scores before normalization. Among these settings, $\tau=1$ gives the lowest MAE and highest expected BA.

\subsection{Processing cost without point clouds}
\label{sec:cost}
We compare software processing costs for three configurations. We time BioCL-MP with complete inputs and without point clouds, as well as a model trained on images and structured data (I+M). We measure the time from stored-file access to both outputs and report preparation and encoding separately from the computation that follows.

\begin{figure*}[!t]
\centering
\includegraphics[width=0.87\textwidth]{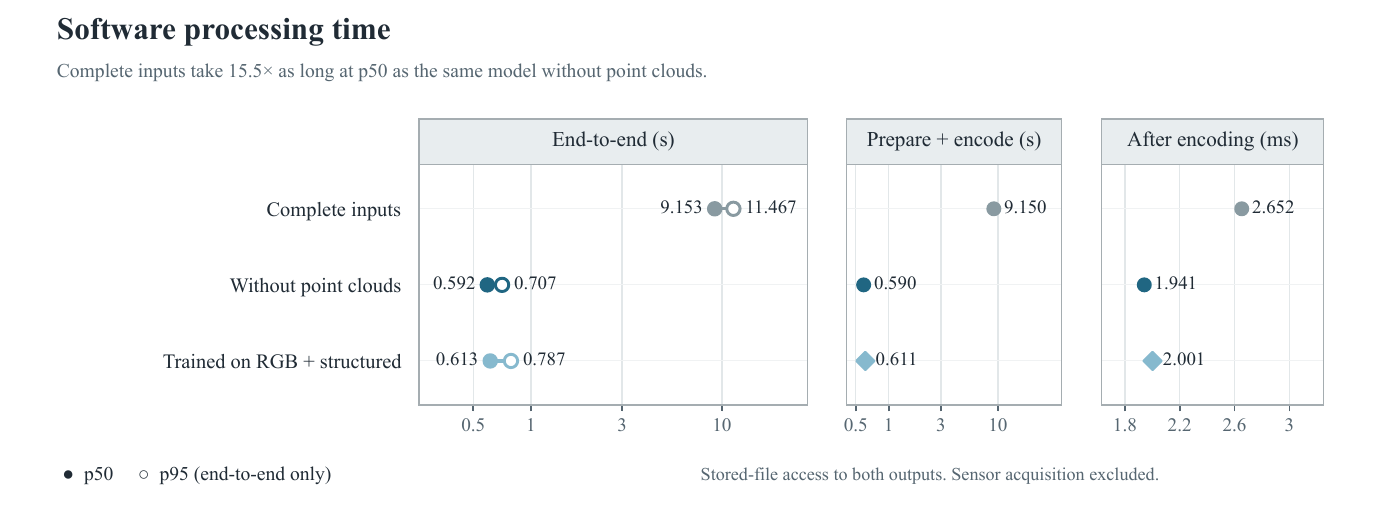}
\caption{Software processing times for three configurations. End-to-end timing covers stored-file access through both outputs and excludes sensor acquisition. Filled markers denote medians (p50), and open circles denote the end-to-end 95th percentiles (p95). The first two panels use logarithmic axes in seconds. Table~\ref{tab:cost} gives the full cost breakdown.}
\label{fig:processing_cost}
\end{figure*}

We run PyTorch 2.12.0 with CUDA 12.6 on an Intel Core i9-13900HX CPU and an NVIDIA GeForce RTX 4060 Laptop GPU. For each seed and configuration, we process each of 30 acquisitions five times at batch size one. Figure~\ref{fig:processing_cost} shows the median (p50) and 95th percentile (p95) of the 3,000 timing observations per configuration across 20 seeds. Table~\ref{tab:cost} gives the timings and resource use.

Median software processing takes 9.153 s with complete inputs and 0.592 s without point clouds, a ratio of 15.5. After encoding, the corresponding medians are 2.652 ms and 1.941 ms. Without point clouds, the model skips point-cloud preparation and encoding as well as cross-modal prediction.

BioCL-MP uses 44.006 million active parameters with complete inputs and 22.098 million without point clouds. Peak GPU memory is 212.02 and 122.01 MiB, respectively. Without point clouds, BioCL-MP and the I+M model use the same number of active parameters.

\section{Discussion}
\label{sec:discussion}
The predicted morphology score estimates the recorded reference score at E0. The treatment probabilities describe the current acquisition. Under the root-based split, the mean absolute change in predicted morphology scores between low and high spraying was close to the change in a separate set of roots acquired at E0 and again without spraying (Figure~\ref{fig:paired_treatment}).

Our group-based evaluation uses experimental groups from the collected dataset. To assess transfer across sites, we would test different locations and imaging devices under a common reference scoring protocol. To extend the task to continuous moisture prediction, we would first validate the recorded percentages against independent measurements of water content. We would then train and evaluate a regression model using validated measurements.

\section{Conclusion}
\label{sec:conclusion}
Across 421 wild ginseng roots and 20 random seeds, separate task weights increased the gains from prediction cues with complete inputs under both split designs. Under the root-based split, BioCL-MP trained with point clouds achieved lower scoring error and higher probability-based balanced accuracy than I+M trained on images and structured data. Both models used only images and structured data at inference.

\section*{Acknowledgements}
The authors thank XMedLab InnoHub for its non-financial support in providing access to real-world application scenarios and data resources. This support was part of a non-commercial, public-interest-oriented academic collaboration aimed at exploring emerging research directions.

This work received no funding. The authors declare no known competing interests.

\section*{AI use disclosure}
We used ChatGPT/Codex (OpenAI) to help prepare and edit the manuscript and to organize the core implementation for public release. We used Images 2.6 (OpenAI) to assist with drafting the schematic illustrations in Figures~\ref{fig:problem} and~\ref{fig:framework}. We reviewed and edited the AI-assisted text, illustrations, and code and take full responsibility for the final manuscript.

\FloatBarrier
\appendix
\counterwithin*{table}{section}
\counterwithin*{figure}{section}
\section{Implementation and evaluation details}
\label{app:implementation}
\subsection{Fold composition}
Table~\ref{tab:fold_counts} lists the test-fold composition for the two splits described in Section~\ref{sec:implementation-settings}. We keep each root's acquisitions and views in the same fold. In the group-based split, we also keep all roots from each experimental group in the same fold.

\begin{table*}[t]
\centering\small
\setlength{\tabcolsep}{4pt}
\caption{Test-fold composition. Acq. counts subsequent acquisitions; each root additionally has one initial reference acquisition. R01--R03 count observations under the three treatments. We keep all roots from each experimental group together in the group-based split.}
\label{tab:fold_counts}
\begin{tabular}{@{}rrrrrrrrrrrr@{}}
\toprule
& \multicolumn{5}{c}{Root-based split} & \multicolumn{6}{c}{Group-based split}\\
\cmidrule(lr){2-6}\cmidrule(l){7-12}
Fold & Roots & Acq. & R01 & R02 & R03 & Groups & Roots & Acq. & R01 & R02 & R03\\
\midrule
1 & 85 & 100 & 22 & 39 & 39 & 9 & 83 & 100 & 12 & 40 & 48\\
2 & 84 & 99 & 21 & 38 & 40 & 9 & 85 & 96 & 31 & 33 & 32\\
3 & 84 & 97 & 22 & 37 & 38 & 8 & 79 & 93 & 22 & 35 & 36\\
4 & 84 & 97 & 22 & 36 & 39 & 10 & 89 & 105 & 22 & 37 & 46\\
5 & 84 & 97 & 22 & 36 & 39 & 9 & 85 & 96 & 22 & 41 & 33\\
\bottomrule
\end{tabular}
\end{table*}

\subsection{Input preparation and encoding}
We inspect crops around the acquisition tray and retain the full image when the specimen approaches the crop boundary or the boundary is uncertain. We resize each image to fit within $224\times224$ pixels while preserving its aspect ratio, then pad the remaining area with RGB values $(124,116,104)$. After scaling pixel values to $[0,1]$, we normalize the channels with means $(0.485,0.456,0.406)$ and standard deviations $(0.229,0.224,0.225)$.

For each point-cloud view, we sample 2,048 points from the corresponding depth scan. We estimate the tray surface on a depth grid sampled every 11 rows and six columns, starting at zero-based row 4 and column 2. We identify regions more than $0.60$ mm above this surface and retain connected regions containing at least 18 grid pixels. Horizontal, vertical, and diagonal neighbors count as connected. We use Euclidean distances on the grid to identify the thick interior as the retained pixels at least 4.5 pixels from the exterior of the retained regions. We then identify thin regions as retained pixels more than 4.5 pixels from that interior.

We select 512 points across the scan and up to 768 from these thin regions. We sample the remaining points from the regions above the tray surface, using the whole scan if needed.

We retain the scanner's recorded coordinates, using the scan row number as the second coordinate. For each axis, we subtract the midpoint of the first and ninety-ninth percentiles, divide by half their difference, and clip to $[-2,2]$.

We encode images with DINOv2 ViT-S/14 and point clouds with Point-MAE, keeping both encoders' parameters fixed \cite{dinov2,pointmae}. From each image's $16\times16$ grid of patch features, we average the features in each non-overlapping $4\times4$ region to obtain 16 features. For each point cloud, we select 64 centers by farthest-point sampling, successively choosing the point farthest from the centers already selected. We group the 32 nearest points around each center and retain the 64 encoded group features. Concatenating the front and back gives 32 image features and 128 point-cloud features, each with 384 dimensions.

We compute current weight as the mean of the weights recorded with the front and back views. We encode the 15--16-year and 18--20-year age groups as 0 and 1, and the two recorded origins A and B as 0 and 1. For these three fields, we compute means and standard deviations from subsequent acquisitions of the training roots. We weight each acquisition by the inverse of the number of subsequent acquisitions for that root. We compute the reference score mean and standard deviation from the E0 scores of the training roots, with equal total weight per root. We use a minimum standard deviation of $10^{-4}$ and apply the training statistics to validation and test observations.

\subsection{Network dimensions}
We use $384\to64$ visual projections with layer normalization and GELU and a $1\to64$ linear layer for each structured field. Each cross-modal predictor has widths $64\to64\to384$, and the shared key MLP has widths $65\to64\to64$. The scoring and treatment heads have widths $64\to64\to1$ and $64\to64\to3$, respectively. Each two-layer network uses GELU between its linear layers. The two task queries have width 64. We use 163 candidate features with complete inputs and 35 without point clouds, following Section~\ref{sec:method}.

\subsection{Baseline training details}
For CoMM pretraining, we generate two independently augmented versions of each observation. In each version, we add zero-mean Gaussian noise with standard deviation 0.1 to each mean visual feature vector with probability 0.5. We use contrastive temperatures of 0.1 for CoMM and 0.03 for M3-JEPA.

For the two additional comparisons using reference features, we first fit a $768\to64\to1$ scoring head on the concatenated mean E0 features from training roots. We keep this head's parameters fixed and train a $64\to128\to768$ mapping to predict the reference features from the representation selected for scoring. In the variant with reference prediction, we score through the predicted reference features. In the control with an auxiliary reference loss, we train the mapping alongside the tasks and use the direct scoring head at inference. Both variants fit the reference scoring head in the first stage and use joint training in the second.

\subsection{Aggregation and paired comparisons}
Within each split, we match the results of each comparison by random seed, including those with the acquisition controls. A positive MAE difference indicates a reduction in scoring error. We express differences in expected balanced accuracy in percentage points; a positive difference indicates higher accuracy.

Table~\ref{tab:comparison_families} defines the comparison families. Within each split, for a family with $K$ contrasts and two metrics, we use the two-sided significance level $0.05/(2K)$ for each approximate paired-seed $t$ interval. The interaction in Figure~\ref{fig:selection}(c,d) and the four contrasts plotted for both splits in Figure~\ref{fig:selection_contrasts} use Prediction and selection. The two root-based pairing and feature-averaging contrasts in Figure~\ref{fig:selection_contrasts} use Correspondence and feature selection. Its last two root-based contrasts use Fixed predictors. For the secondary cross-modal retrieval comparisons, we report pointwise 95\% paired-seed $t$ intervals.

\begin{table*}[t]
\centering\small
\caption{Families used for paired comparisons of MAE and expected balanced accuracy. Each family is corrected separately across its $K$ contrasts and both metrics. I+M denotes the model trained on images and structured data in Table~\ref{tab:ginseng_main}.}
\label{tab:comparison_families}
\begin{tabularx}{\textwidth}{@{}p{0.19\textwidth}rX@{}}
\toprule
Family & $K$ & Included contrasts\\
\midrule
Published baselines & 5 & BioCL-MP versus CoMM, M3-JEPA, the PRISM-MTL-based comparison, OMIB, and PIReg (which uses E0 observations during training)\\
Prediction and selection & 4 & Cue gain with separate task selectors; gain from separate task selectors when cues are present; interaction between the two choices; auxiliary prediction without cues\\
Correspondence and feature selection & 3 & Prediction targets from the same root versus another root; individual features versus modality averages; task-specific weighting of individual features versus shared weighting of modality averages\\
Fixed predictors & 2 & Cues versus no cues with identical visual projections and predictors; predictions for each acquisition versus their mean over training roots\\
Input configurations & 3 & Complete-input BioCL-MP versus I+M; I+M versus structured data alone; BioCL-MP without point clouds versus I+M\\
Reference supervision & 2 & The variant with reference prediction versus BioCL-MP and versus the control with an auxiliary reference loss\\
Basic controls & 6 & BioCL-MP versus concatenation, attention, DG-MVL, weight alone, and structured data alone; structured data versus weight alone\\
Acquisition controls & 2 & BioCL-MP versus specimen and acquisition information and versus image background statistics\\
Missing inputs versus published baselines & 5 & BioCL-MP without point clouds versus the five methods listed under Published baselines, each evaluated with complete inputs\\
\bottomrule
\end{tabularx}
\end{table*}

\subsection{Cross-modal prediction and retrieval metrics}
We use unit-normalized predicted and target features for the correspondence analysis and compute MSE over 384 coordinates. To form the constant target, we average normalized features within each training root, average across roots, and normalize the result again. We rank candidates by cosine similarity, divide credit among ties, and exclude observations with a single candidate. Figure~\ref{fig:correspondence} reports the MSE and retrieval results.

\subsection{Implementation of acquisition controls}
\label{app:acquisition_controls}
For the control using recorded information in Section~\ref{sec:group-evaluation}, we use age group, size category, origin, experimental-group identifier, and acquisition date. We encode each field with one binary indicator per category observed in the training data. We fit a linear scoring model with an L2 penalty coefficient of 1 and a logistic classifier with inverse regularization strength $C=1$. We give each training root equal total weight and encode categories absent from training as zero indicators.

For the background control, we extract color statistics from six border patches in each front and back image. We locate the tray and expand its bounding box by 8\% of its height and width on each side. We sample all patches outside the expanded box. We compute the 10th, 50th, and 90th percentiles of each RGB channel in each patch, giving 108 features across the two views. We standardize these features using training statistics computed with equal total weight per root. We then fit a linear scoring model with an L2 penalty coefficient of 10 and a logistic classifier with $C=0.1$. Both logistic classifiers allow up to 500 optimization iterations. For each split design, both controls use the fixed set of five folds. We pool the predictions from the five test folds and compute MAE and expected BA using the same weights and definitions as for BioCL-MP.

\subsection{Acquisition station and reference morphology scores}
\label{app:reference_scores}

\begin{figure}[!t]
\centering
\includegraphics[width=\columnwidth]{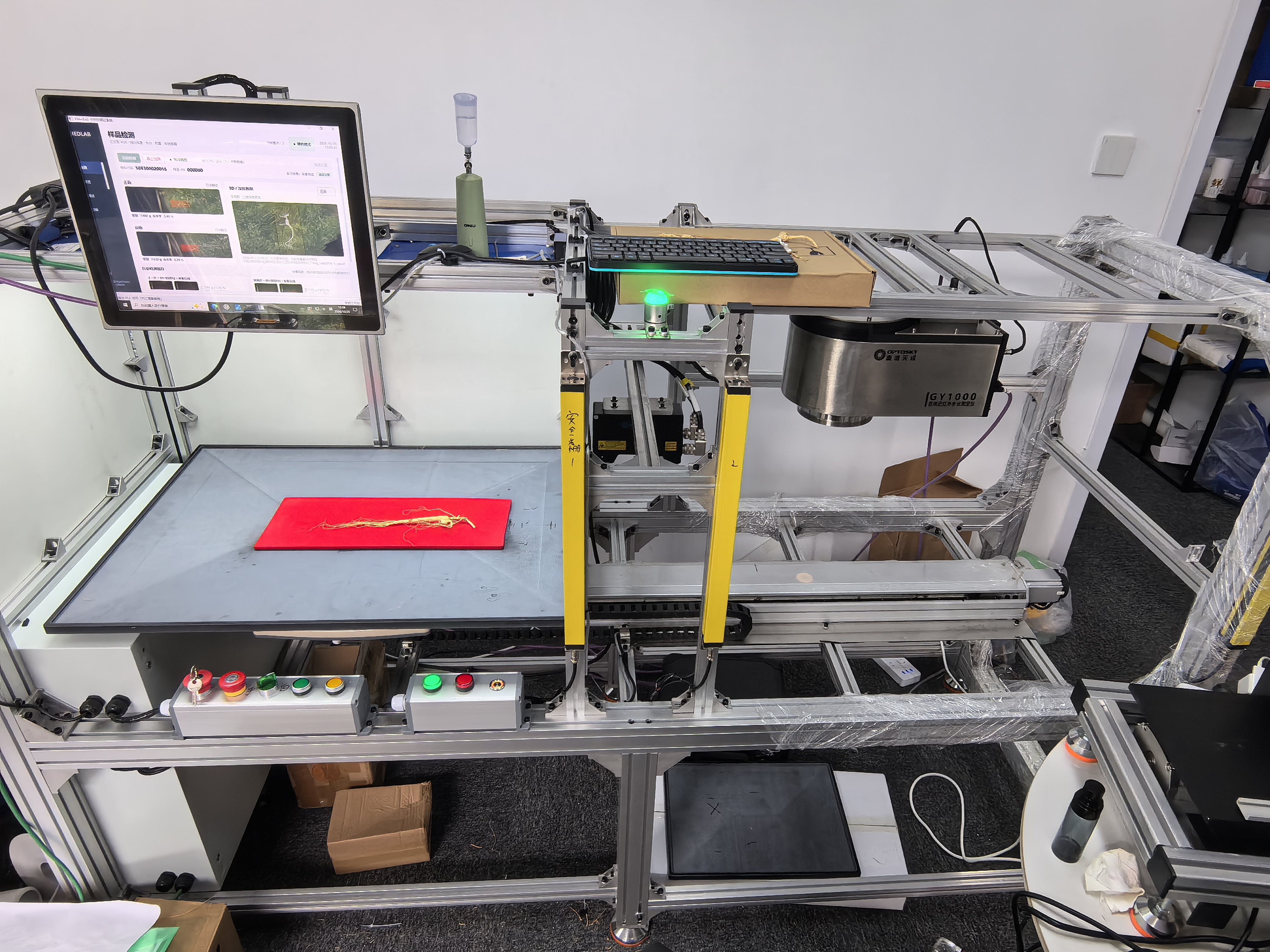}
\caption{Integrated acquisition station with a wild ginseng root on the specimen tray. We acquire both sides with an RGB camera and a 3D laser profiler and record side-specific moisture readings with a non-contact infrared analyzer.}
\label{fig:acquisition_station}
\end{figure}

\begin{figure*}[!t]
\centering
\includegraphics[width=0.82\textwidth]{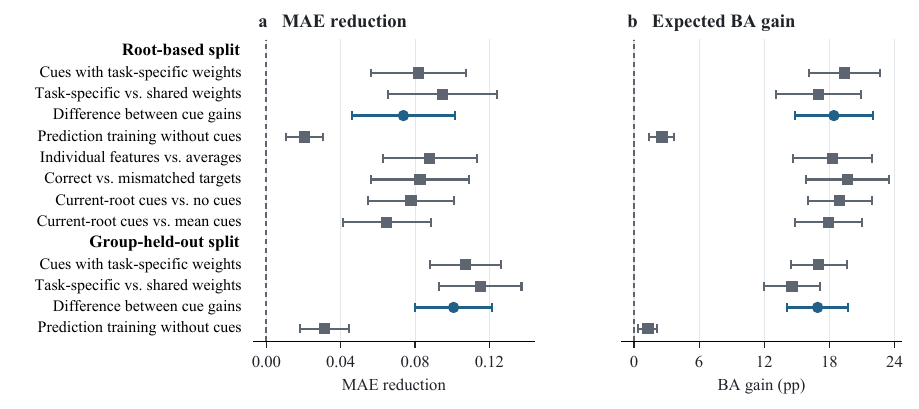}
\caption{Paired comparisons for prediction and selection. Points and bars show paired gains and Bonferroni-adjusted seed-based $t$ intervals. Positive values favor the first configuration named in each row. The comparison between task-specific and shared weights uses cues in both configurations. To compare cue gains, we subtract the gain with shared weights from the gain with task-specific weights. For the last two root-based contrasts, we keep the parameters of the visual projections and predictors fixed.}
\label{fig:selection_contrasts}
\end{figure*}

\begin{figure*}[!t]
\centering
\includegraphics[width=0.82\textwidth]{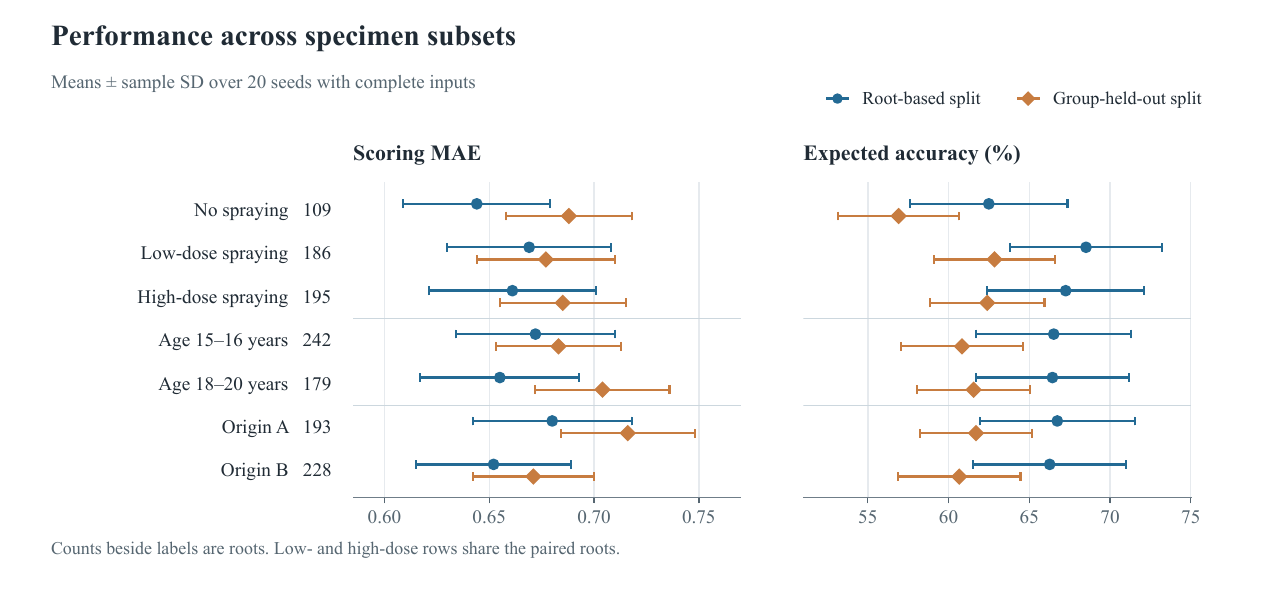}
\caption{Performance with complete inputs across specimen subsets. Points and bars show means and sample standard deviations across 20 seeds. Numbers beside the subsets show root counts. Table~\ref{tab:condition_performance} gives acquisition counts and the exact estimates.}
\label{fig:condition_performance}
\end{figure*}

\begin{table*}[!t]
\centering
\begin{minipage}[t]{0.485\textwidth}
\vspace{0pt}
\centering\small
\caption{Recorded E0 reference morphology scores across the study roots. SD denotes the sample standard deviation.}
\label{tab:reference_scores}
\begin{tabularx}{\columnwidth}{@{}Xr@{}}
\toprule
Statistic & Value\\
\midrule
Roots with a recorded score & 421\\
Mean (SD) & 93.72 (1.46)\\
Median & 93.57\\
Range & 91.26--97.56\\
\bottomrule
\end{tabularx}
\end{minipage}
\hfill
\begin{minipage}[t]{0.485\textwidth}
\vspace{0pt}
\centering\small
\caption{Mean selection weight (\%) by input source under the root-based split, with sample standard deviations across 20 seeds.}
\label{tab:source_weights}
\begin{tabularx}{\columnwidth}{@{}Xrr@{}}
\toprule
Source & Scoring & Treatment\\
\midrule
Images & $37.23 \pm 3.00$ & $45.15 \pm 3.38$\\
Point clouds & $31.55 \pm 3.44$ & $36.68 \pm 3.66$\\
Weight & $5.44 \pm 0.54$ & $4.06 \pm 0.43$\\
Age group & $20.27 \pm 2.60$ & $10.53 \pm 1.29$\\
Origin & $5.50 \pm 0.84$ & $3.59 \pm 0.38$\\
\bottomrule
\end{tabularx}
\end{minipage}
\par\medskip
\begin{minipage}[t]{\textwidth}
\vspace{0pt}
\centering\small
\setlength{\tabcolsep}{3pt}
\caption{Processing costs for three input and training configurations. We time the steps from accessing stored files to producing both outputs, excluding sensor acquisition. p50 and p95 summarize the timing observations. We count active encoder and prediction parameters, with shared storage counted once. I+M denotes images and structured data.}
\label{tab:cost}
\begin{tabularx}{\textwidth}{@{}Xrrrrrr@{}}
\toprule
Configuration & \shortstack{Prepare +\\encode\\p50 (s)} & \shortstack{After\\encoding\\p50 (ms)} & \shortstack{Total\\p50 (s)} & \shortstack{Total\\p95 (s)} & \shortstack{Parameters used\\in inference\\(millions)} & \shortstack{Peak GPU\\memory (MiB)}\\
\midrule
BioCL-MP: complete inputs & 9.150 & 2.652 & 9.153 & 11.467 & 44.006 & 212.02\\
BioCL-MP: without point clouds & 0.590 & 1.941 & 0.592 & 0.707 & 22.098 & 122.01\\
Model trained on I+M & 0.611 & 2.001 & 0.613 & 0.787 & 22.098 & 122.00\\
\bottomrule
\end{tabularx}
\end{minipage}
\end{table*}

For each included root, the scoring workbook lists the E0 score averaged across the three experts and the age band in separate fields. Table~\ref{tab:reference_scores} summarizes their distribution.

\subsection{Additional result displays}
Figure~\ref{fig:selection_contrasts} reports the paired comparisons for cue selection across splits. Figure~\ref{fig:condition_performance} compares performance across specimen subsets. Tables~\ref{tab:source_weights} and~\ref{tab:cost} give the exact values underlying the selection-weight and processing-time plots.

\onecolumn
\twocolumn

\end{document}